\documentclass[11pt]{article}
\usepackage[preprint]{acl}
\usepackage{enumitem}
\usepackage{subcaption}
\usepackage{float}
\usepackage[T1]{fontenc}
\usepackage{xurl}
\usepackage{times,graphicx,booktabs,xcolor,amssymb,pifont,tikz,framed}
\usetikzlibrary{positioning,calc,arrows.meta}
\usepackage{capt-of}
\usepackage{url}
\newcommand{\sys}[1]{\textit{{OpenResearchFlow}}}
\title{OpenResearchFlow: Collecting Authentic Research Trajectories through Interactive Graph Annotation}
\author{
    Ruochen Li\thanks{Contributed equally to this work (Appendix~\ref{app:contributions}).},
    Yanning Zhu\footnotemark[1],
    Zhiyu Yang,
    Zhiyu Chen\\
  The University of Texas at Dallas\\
  \texttt{[ruochen.li,yanning.zhu,zhiyu.yang,zhiyu.chen2]@utdallas.edu}
}
\begin{document}
\maketitle
\vspace{-4mm}
\raggedbottom
\begin{abstract}
Scientific ideas evolve as researchers draw insights from results, revisit assumptions, and decide what to try next.
The path they take, together with the evidence and reasoning behind each step, constitutes an authentic research trajectory.
The Research Progress Graph (RPG) represents this trajectory as typed research states connected by cognitive transitions.
However, collecting such trajectories remains challenging, because project records capture only part of the RPG and leave much of the reasoning and evidence behind each decision unrecorded.
We present
\sys{}\footnote{
\raggedright
Platform: \url{https://openresearchflow.org/}.}\footnote{Git Repository: \url{https://github.com/celestiamkni/research-trajectory}}\footnote{Demo video: \url{https://www.youtube.com/watch?v=Bbzxpz4N8w4}.},
a platform that combines an AI Interview with an Interactive Canvas to collect these trajectories from the researchers who made the decisions, for past or ongoing projects.
During the interview, they type or dictate their recollections and upload materials---papers, meeting notes, slides, or code revisions---to guide the conversation.
Authors can inspect the resulting graph and revise proposed connections directly on the Interactive Canvas or through the Canvas Assistant.
We recruited five researchers to annotate their own work, covering ten completed papers and three ongoing projects.
We evaluate annotation efficiency and trajectory quality and examine how interactive refinement improves trajectory reconstruction.
The results suggest that \sys{} can collect authentic research trajectories at scale to support the development and evaluation of research agents.
\end{abstract}
\section{Introduction}
\begin{figure}[t]
\centering
\includegraphics[width=\columnwidth]{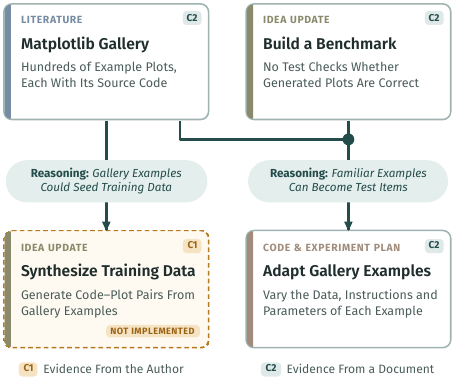}
\caption{Part of the RPG for MatPlotAgent, reconstructed with \sys{} from an author interview. Each state shows its type and evidence badge, and each transition shows its reasoning. The dot marks a transition with two source states.}
\vspace{-5mm}
\label{fig:figure1}
\end{figure}

\begin{figure*}[t]
\centering
\includegraphics[width=\textwidth]{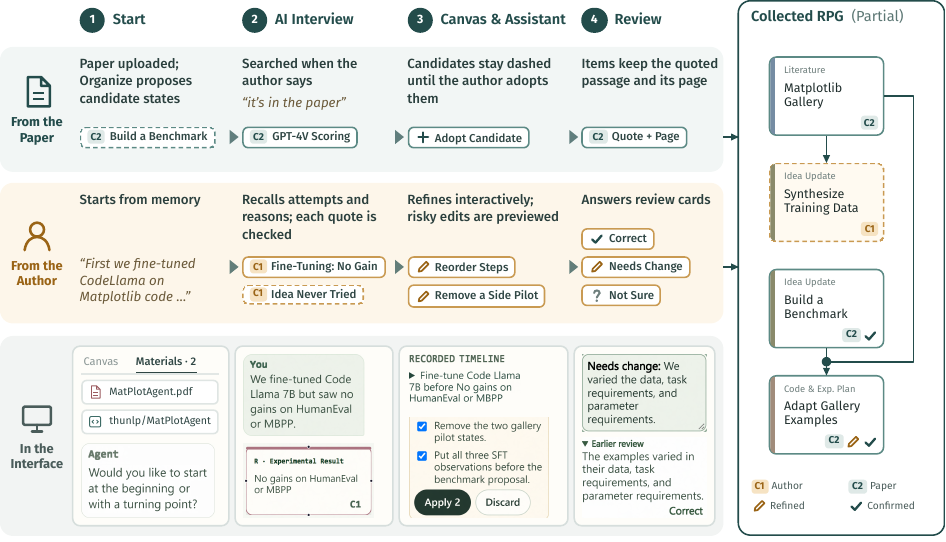}
\caption{Workflow of \sys{} in four stages, shown with a MatPlotAgent session. ``From the Paper'' shows what the system draws from uploaded documents (C2). ``From the Author'' shows what it records from the author (C1). Run-time screenshots in Appendix~\ref{app:screens}. The AI Interview, Canvas and Canvas Assistant share one RPG, part of which appears in right panel. Invited annotators can submit author-reviewed RPGs for trajectory collection.}
\vspace{-4mm}

\label{fig:workflow}
\end{figure*}

Research agents are increasingly used to propose ideas, revise plans, and run experiments in autonomous research systems \citep{lu2024aiscientist,si2025ideas}.
Improving these agents requires a better understanding of how human researchers make the same decisions, including what evidence they have at each point and why they choose one direction over another.
However, a published paper reports the method that worked and its results, but rarely the path that led to them.
In our prior work \citep{li-chen-2026-rpg}, we referred to this path as the \emph{authentic research trajectory} and proposed the \emph{Research Progress Graph} (RPG) to represent it.
In an RPG, nodes are research states, such as questions, ideas, insights, and results, and transitions record when and why earlier states lead to later ones.
As Figure~\ref{fig:figure1} shows for MatPlotAgent \citep{yang2024matplotagent}, exploring the Matplotlib gallery led the authors to an idea they never implemented and, together with their decision to build a benchmark, to adapting gallery examples for it.

However, collecting such trajectories remains challenging.
Untried alternatives and the reasons behind each turn often exist only in the authors' memory, while the supporting evidence is scattered across slides, notes, and code.
In the RPG study, an expert annotated each project by hand, which took one to two hours or more per project, and the authors saw the graph only after the expert had finished.

To address these problems, we present \sys{}, a platform on which authors record their own research trajectories, for completed or ongoing projects.
An \textbf{AI Interview} asks about the project, starting from the author's memory and guided by any uploaded paper, and drafts states and transitions that quote the author's words or the uploaded papers, slides, notes, and code.
On the \textbf{Interactive Canvas}, authors inspect the growing graph, correct or adopt the drafted items, link implemented ideas to code, and tidy the graph directly or through the \textbf{Canvas Assistant}, so that every submitted item is confirmed, written, or adopted by the author.

We evaluated \sys{} with five researchers, who recorded 13 of their own projects (ten completed and three ongoing) with a median estimated interview time of 45 minutes per project.
An independent audit found that 21 of 24 sampled objects were fully supported by their cited sources, and that 15 of these do not appear in the published paper.
In a small comparison on two projects, the graphs also contained fewer unsupported objects than reconstructions that the same authors made with a general-purpose chatbot.

\section{Related Work}
\paragraph{Autonomous Research Ideation.}
Recent work has explored LLM-based research agents that generate and refine ideas from the literature and from feedback, such as ResearchAgent \citep{baek-etal-2025-researchagent} and Chain of Ideas \citep{li-etal-2025-chain-ideas}.
End-to-end discovery systems extend this process to implementation and experimentation, carrying an idea through to empirical results \citep{li2024mlrcopilot,lu2024aiscientist,jansen-etal-2025-codescientist}.
LDC~\citep{li2024ldc} learns to generate ideas that balance novelty, feasibility and effectiveness through fine-tuning and reinforcement learning, whereas ResearchTown~\citep{yu2025researchtown} simulates a research community of agents and papers to propose new ideas.
These systems are typically evaluated on their outputs: ideas are judged by experts \citep{si2025ideas}, papers are scored by automated reviewers \citep{lu2024aiscientist}, and forecasts are compared with papers published later \citep{ajith2026prescience}.
By contrast, data that describe the research process itself remain limited, and the few existing sources capture only a part of it.
ResearchTrails extracts research decisions from repository commits \citep{gong2026trails}; however, the reasons behind these decisions are inferred, and ideas that never reached the code leave no trace.
Document-based approaches are limited to what was written down: IdeaTrail synthesizes ideation trajectories backward from papers and proposals \citep{guo2026ideatrail}, and MOOSE-Star decomposes papers into background, inspirations and hypothesis increments \citep{yang2026moosestar}, so the reasoning in both is generated rather than reported by the researchers.
To address this gap, our prior work proposed the RPG \citep{li-chen-2026-rpg} to record the whole trajectory, including untried ideas and the evidence and reasoning behind each step, and argued that authentic trajectories annotated by authors can serve as training and evaluation data for research agents.
Each graph, however, had to be annotated by hand.
\sys{} builds on this schema and removes the annotation bottleneck by letting authors construct their own RPGs, with each step linked to their own words, documents or code.

\newcommand{\yes}{$\checkmark$}
\newcommand{\no}{$\times$}
\newcommand{\partly}{$\circ$}
\begin{table}[t]\centering\footnotesize
\setlength{\tabcolsep}{2pt}
\begin{tabular*}{\columnwidth}{@{}l@{\extracolsep{\fill}}ccccc@{}}
\toprule
Source & Struct. & Reason & Untried & Linked & Conf.\\
\midrule
Timeline interviews$^{a}$ & \no & \yes & \yes & \no & \no\\
Commit histories$^{b}$ & \yes & \no & \no & \yes & \no\\
Paper synthesis$^{c}$ & \yes & \no & \partly & \yes & \no\\
LLM interviewers$^{d}$ & \no & \yes & \yes & \no & \no\\
RPG case studies$^{e}$ & \yes & \yes & \yes & \no & \partly\\
\midrule
\sys{} & \yes & \yes & \yes & \yes & \yes\\
\bottomrule
\end{tabular*}
\vspace{-1.5mm}
\caption{Sources of research-trajectory data and what each supports. \small \textbf{Struct.}: structured representation. \textbf{Reason}: rationale stated by the researcher rather than inferred or generated. \textbf{Untried}: ideas that were never implemented. \textbf{Linked}: steps can point to the document or code they come from. \textbf{Conf.}: the researcher can confirm each recorded step. \yes{}~yes, \partly{}~partly, \no{}~no. $^{a}$\citet{gruber2024trajectory}; $^{b}$\citet{gong2026trails}; $^{c}$\citet{guo2026ideatrail}; $^{d}$\citet{wuttke2024conversational,anugraha2026sparkme}; $^{e}$\citet{li-chen-2026-rpg}.}
\vspace{-5mm}
\label{tab:related}
\end{table}

\vspace{-2mm}
\paragraph{LLM-based Interview.}
Interviews have long been used to study how researchers develop ideas.
\citet{inie2022ideas} combined surveys and interviews to examine how researchers manage ideas, and \citet{gruber2024trajectory} interviewed doctoral researchers who drew timelines of how their research ideas developed.
More recently, LLMs have made such interviews scalable.
\citet{cuevas2025qualitative} compared LLM-based and scripted chatbots in a large user study, and \citet{wuttke2024conversational} examined LLMs as adaptive survey interviewers.
SparkMe plans questions by simulating conversation rollouts that balance topic coverage, the discovery of new themes and cost \citep{anugraha2026sparkme}, while AInterviewer supports designing, piloting and running AI-led interviews \citep{gardhus2026ainterviewer}.
In all of these, however, the output is a transcript that must be analyzed afterwards.
In \sys{}, by contrast, the interview builds a structured graph during the conversation.
The interviewee can inspect and correct this graph, drafted items carry checked quotations, and every item is confirmed, written or adopted by the author.
Table~\ref{tab:related} compares these sources.

\section{OpenResearchFlow}
\label{sec:system}
\sys{} allows researchers to record the trajectories of their own projects as RPGs.
In Figure~\ref{fig:workflow}, the AI Interview covers the first two stages, the Canvas and Canvas Assistant cover the third, and review in the fourth stage takes place in both, with all three components operating on one shared RPG.
The design follows four principles:
\begin{itemize}[leftmargin=*,nosep,topsep=2pt]
    \item \textbf{Beyond the paper.} The interview targets what papers omit, such as untried ideas, reasons and order, and documents serve as evidence.
    \item \textbf{Item-level provenance.} Every item records its source. Every quotation must match that source.
    \item \textbf{Author-controlled content.} Model output remains a proposal until the author confirms it, and the author's own edits take precedence over those of the agents.
    \item \textbf{Versioned, consented records.} Each submission is an immutable version shared with the author's consent.
\end{itemize}
\vspace{-2mm}

\paragraph{RPG Schema Definition.}
Each project is stored as an RPG \citep{li-chen-2026-rpg} with eight state types (Research Question, Idea Update, Insight, Challenge, Literature Search, Literature, Code \& Experiment Plan, and Experimental Result) and cognitive transitions that link one or more source states to a target and record the reasoning behind the move.
We extend the schema in three ways.
\emph{Evidence} links each item to its quotations and is shown as a badge, with C1 for the author, C2 for a document, and C3 for code at a pinned revision.
\emph{Status} marks an item as a candidate, confirmed, or rejected, and candidates and uncertain transitions are drawn dashed.
\emph{Timeline constraints} record order separately from transitions, so that order is not mistaken for causation.

\paragraph{AI Interview.}
Authors may upload papers, slides, notes, or code, import a repository at a chosen revision, or start from memory alone.
Uploaded code is never executed, and an optional Organize step turns documents into candidate states, keeping the order in which a document presents events only as a candidate ordering.
Regardless of the uploaded materials, the interview starts from the author's memory.
In each turn, the interviewer proposes a reply, a follow-up question, and graph edits whose evidence quotes the author or the materials.
It poses one question at a time, separates what was tried from what was observed, and asks what changed the author's mind.
A recall plan defers details the author cannot remember rather than pressing for them, and when the author refers to the paper, the interviewer retrieves the relevant pages before answering.
Drafted items are then checked in review cards of up to six items, which the author answers with Correct, Needs change, or Not sure.
When the author requests a change, the interviewer revises the card and asks again.
A Not sure answer keeps a transition explicitly uncertain, and an unclear card is reworded rather than counted as agreement.
Items can be confirmed only in this way.
Details of the interviewer's inputs, speech input, and model configuration are given in Appendix~\ref{app:impl}.

\paragraph{Canvas and Canvas Assistant.}
The Canvas displays the same RPG as it grows, both as a graph and as a timeline for checking order, and shows the evidence and check status of each item so that a statement can be compared with its quotation.
Authors can edit, connect, and adopt items directly and link implemented ideas to the code of their stage.
These edits take precedence over agent proposals.
The Canvas Assistant handles natural-language requests in three tiers, applying tidying edits directly, recording small facts that the author states without a source, and redirecting anything that requires recollection to the interview.
Removals, merges, edits affecting three or more items, and rewrites of sourced text are previewed before they are applied, and instructions to the assistant never become evidence.
``Check the Canvas'' then reviews the whole graph through review cards, including edits made by the assistant.

\paragraph{Quality Assurance.}
Quality checks are applied when an agent writes, when the author confirms, and when the author submits.
A second model call audits each proposed addition, quotations must match their sources exactly, and removals or reordering require the author's own statement.
No agent can confirm an item or change a confirmed one, and each confirmation is bound to a digest of the confirmed content, so any later edit withdraws it.
At submission, only confirmed items, items the author wrote or recalled, and adopted connections are kept, and the server verifies this before storing the version (Appendix~\ref{app:impl}).

\section{Example Walkthrough: MatPlotAgent}
\label{sec:case}

This section illustrates how \sys{} was used to reconstruct the RPG of MatPlotAgent~\citep{yang2024matplotagent} in an interview with one of its authors (Figure~\ref{fig:workflow}; full transcript in the supplementary material).
The published paper describes the final system, but not the unsuccessful attempts and unimplemented ideas that preceded it, nor why they were set aside.

\paragraph{Recovering unreported attempts and ideas.}
Starting from the author's memory and guided by the uploaded paper, the AI Interview revealed an early attempt that the paper does not report.
The team had fine-tuned Code Llama~7B on code containing \texttt{import matplotlib}, which yielded no gain on HumanEval or MBPP (turns 8--9).
\sys{} recorded the attempt and its result as two candidate states, with the author's words as their source and C1 badges (Figures~\ref{fig:workflow} and~\ref{fig:mpa-app-ai-interview}).
When the interviewer then asked what the team had first tried with synthetic training data, the author corrected the premise.
Data synthesis had never been implemented, and the author recalled, without certainty, that the idea had seemed too immature to justify the risk (turns 10--13).
The state recording this idea was linked to these turns, and the review card that the author accepted preserved this uncertainty.

\paragraph{Recording transitions with stated reasons.}
Later, the author explained that the team had decided to build a benchmark for evaluating data visualization agents (turn 18).
Figure~\ref{fig:figure1} shows part of the resulting RPG.
In this graph, \textit{Matplotlib Gallery} leads to \textit{Synthesize Training Data}, which has no outgoing transition because it was never implemented.
Together with \textit{Build a Benchmark}, the same state leads to \textit{Adapt Gallery Examples} through a single transition with two source states (turn 20).

\paragraph{Refining and reviewing the graph.}
The Canvas showed each state's position on the recorded timeline, and the Canvas Assistant previewed edits that reordered and removed states before applying them (Figures~\ref{fig:workflow} and~\ref{fig:mpa-app-canvas-assistant}).
When a review card stated that the author could not recall how the benchmark examples had been perturbed, the author answered ``Needs change'', supplied the perturbations and confirmed the revised card (Figures~\ref{fig:workflow} and~\ref{fig:mpa-app-review}; turns 79--82).
Because the graph contains only transitions that the author stated or confirmed, and none inferred from the order of events, it remains faithful to the author's account.

\relax{}
\section{Evaluation}
\label{sec:eval}
This section examines whether \sys{} can collect authentic research trajectories at a cost that allows collection at scale.
Five researchers used \sys{} to annotate 13 of their own projects, ten completed and three ongoing (Table~\ref{tab:collection}).
All five are senior PhD students in NLP and multimodal learning with at least three main-conference papers each, and two of them are authors of this paper.
All interviews used \textsc{GPT-6.2 Astra}.
We report four analyses, which cover the effort required, the quality of the recorded graphs, a comparison with a general-purpose chatbot, and the corrections authors made during review.

\begin{table}[t]\centering\small
\setlength{\tabcolsep}{3pt}
\begin{tabular*}{\columnwidth}{@{}l@{\extracolsep{\fill}}r@{}}
\toprule Measure & Value\\
\midrule
\multicolumn{2}{@{}l}{\textit{Scope}}\\
Authors & 5\\
Projects (completed / ongoing) & 13 (10 / 3)\\
Projects per author & 3, 4, 2, 2, 2\\
\midrule
\multicolumn{2}{@{}l}{\textit{Effort per project}}\\
Interview time, min, median [range] & 45 [30--90]\\
Sessions, median & 2\\
Single-session projects & 2/13\\
Submitted versions, median & 3\\
\midrule
\multicolumn{2}{@{}l}{\textit{Final graphs}}\\
States per project, median [range] & 16 [15--29]\\
Transitions per project, median [range] & 16 [6--28]\\
Multi-source transitions & 18/217\\
States citing the author's own words & 238/260\\
Items confirmed by the author & 195/477\\
\midrule
\multicolumn{2}{@{}l}{\textit{Review cards}}\\
Accepted & 201/235\\
Changes requested & 22/235\\
Marked uncertain & 4/235\\
Deferred or superseded & 8/235\\
\bottomrule\end{tabular*}
\caption{Statistics of scope, effort, final graphs and review answers for the 13 projects.}\label{tab:collection}
\vspace{-4mm}
\end{table}

\paragraph{Efficiency analysis.}
Interview time was estimated from message timestamps, with each interval between consecutive messages capped at two minutes and gaps longer than 30 minutes treated as session boundaries.
As shown in Table~\ref{tab:collection}, the median interview time was 45 minutes per project, and most projects took more than one session.
In our earlier study \citep{li-chen-2026-rpg}, annotating a project by hand typically took an expert one to two hours, and more than two hours for an on-policy distillation project.
Because these figures were recalled by the team and measured differently, we do not derive a speed-up from them.
Unlike manual annotation, however, \sys{} requires no expert annotator, so the size of a collection grows with the number of participating authors rather than with annotator time.

\paragraph{Quality analysis.}
This analysis assesses whether the recorded states and transitions are supported by their cited sources and how much of what authors recorded is absent from the final paper.
Two experts in a related field, who had annotated none of the projects, audited three completed projects drawn at random from three different authors, namely DSDBench \citep{yang2025dsdbench}, LDC \citep{li2024ldc} and ADSC \citep{deniz2026adsc}.
From each project, three states, three cognitive transitions, one background link and one timeline constraint were sampled at random, giving 24 objects.
A transition with several sources was judged together with its source states, target and reasoning.
Both auditors judged every object on whether the final paper reports it and whether its cited sources support it, and they resolved disagreements through discussion.
An author's recollection can fully support a step whose records no longer exist, provided that the graph attributes the step to the author.
The three ongoing projects have no final paper and were therefore not audited.

\begin{table}[t]\centering\small
\setlength{\tabcolsep}{3pt}
\begin{tabular*}{\columnwidth}{@{}l@{\extracolsep{\fill}}rr@{}}
\toprule Audit outcome & Objects & Projects\\
\midrule Fully supported by cited sources & 21/24 & 3/3\\
\quad of which not appearing in the final paper & 15/21 & 3/3\\
\qquad also corroborated by a record & 4/15 & 3/3\\
No cited source, confirmed by the author & 3/24 & 3/3\\
\bottomrule
\end{tabular*}
\caption{Audit of 24 objects from 3 completed projects. Indented rows use the row above as the denominator.}\label{tab:audit}
\vspace{-5mm}
\end{table}

As can be seen from Table~\ref{tab:audit}, every object with cited sources was fully supported by them, and the three objects without sources are timeline constraints confirmed by their authors.
Most supported objects (15 of 21) do not appear in the final paper, and each audited project contributed at least one such object that is also corroborated by a record from the time.
The supported objects draw on four kinds of sources, namely the authors' interview statements, presentation slides, Git commits and the papers.
For example, the DSDBench graph records an attempt to inject errors through the abstract syntax tree, which was later dropped in favor of LLM-based injection with execution tracing.
The author recalled this attempt in the interview and progress slides from the period corroborate it, but the paper \citep{yang2025dsdbench} does not mention it.

\paragraph{Comparison with a general-purpose chatbot.}
To examine whether a general-purpose chatbot would suffice, two authors each reconstructed one of their completed projects in both conditions.
Both conditions used the same materials and the same model (\textsc{GPT-6.2 Astra}), and the chatbot also received a prompt that describes the RPG schema and asks for a source for every item (Appendix~\ref{app:chatbot}).
Both authors used \sys{} first and the chatbot second, without access to the earlier graph, so the fixed order may affect the chatbot condition in either direction.
For each project and condition, the two auditors judged a random sample of eight objects, four of them transitions, without knowing the condition and following the protocol above.

\begin{table}[t]\centering\small
\setlength{\tabcolsep}{3pt}
\begin{tabular*}{\columnwidth}{@{}l@{\extracolsep{\fill}}rr@{}}
\toprule & \sys{} & Chatbot\\
\midrule
Time, min (P1, P2) & 43, 32 & 55, 48\\
Not fully supported & 1/16 & 4/16\\
No basis in materials or author & 0/16 & 1/16\\
Order presented as causation & 0/8 & 1/8\\
Supported, absent from paper & 5/16 & 4/16\\
\bottomrule\end{tabular*}
\caption{Comparison with a general-purpose chatbot on two projects (P1, P2). Error types can overlap.}\label{tab:chat}
\vspace{-4mm}
\end{table}

Table~\ref{tab:chat} compares the two conditions.
Reconstruction took less time with \sys{} on both projects. Its graphs contained 18 and 12 states, or 2.39 and 2.67 minutes of reconstruction time per state.
In the second project, the author reported noticing a problem late in the chatbot session and spending additional time re-explaining the trajectory.
The \sys{} graphs contained fewer objects that were not fully supported by their cited sources (1 vs.\ 4 of 16), and only the chatbot produced an object with no basis and a transition that presented temporal order as causation.
Both conditions recorded supported objects that are absent from the paper.

\paragraph{Interaction analysis.}
Authors accepted 85.5\% of the 235 review cards and requested changes on 9.4\% (Table~\ref{tab:collection}), and these shares are computed over cards rather than graph items.
Because review answers are archived as author messages, each correction can be traced to the change it produced.
For example, in the MatPlotAgent session (supplementary transcript, turns 79--82), a draft recorded that the team had perturbed the benchmark examples but noted that the specific changes could not be recalled.
The author added three kinds of changes, to the data, the task requirements and the parameter requirements, after which the interviewer revised the state and the author accepted the revised summary.
In the final graphs, 195 of the 477 states and transitions carry an explicit confirmation by the author.
The remaining items were written or recalled by the authors or adopted on the Canvas, because unadopted candidates are excluded from a submission.
Canvas Assistant conversations are not archived and are therefore not analyzed.

These results suggest that authors can record a trajectory without an expert annotator, that the recorded objects are supported by their cited sources, and that much of what authors record does not appear in their papers.
In a small comparison, the graphs also contained fewer unsupported objects than reconstructions made with a general-purpose chatbot.
These findings indicate the potential of \sys{} to collect authentic research trajectories at scale for developing and evaluating research agents.

\section{Discussion and Limitations}

A prefix of an RPG and the decision that followed it can serve as a reference for comparing how researchers and research agents respond to the same evidence, provided that the prefix excludes what the researcher did not yet know, such as the final paper or code.
Steps linked to code at a pinned revision could also be used to test whether an agent can reproduce the corresponding experiment.
The collection is small and comes from a single research area, so the findings may not generalize to other fields.
Retrospective interviews also rely on memory, which the interviewer's questions may influence.
Further work is needed to cover more research areas and interview models.

\section*{Ethics Statement}
All participants annotated their own projects and agreed to the consent text in Appendix~\ref{app:consent} before submitting.
Because uploaded materials may contain unpublished work or private communications, they are shared only with the research team, and model training or public release requires separate permission, which all participants granted.
Two of the five participants are authors of this paper.

\bibliography{references}
\appendix
\onecolumn
\section{Author Contributions}
\label{app:contributions}

\noindent \textbf{Ruochen Li} led the project and coordinated
development. Contributions include system and workflow
design, layout design, Canvas Assistant implementation,
experiment design, annotator recruitment, data annotation,
quality control, and manuscript writing.\\
\vspace{-3mm}

\noindent \textbf{Yanning Zhu} led the engineering and deployment
of the platform. Contributions include system architecture,
UI design, Interactive Canvas and backend implementation, iterative
development, system testing, and demo video recording.\\
\vspace{-3mm}

\noindent \textbf{Zhiyu Yang} designed and implemented the initial
AI Interview prototype, annotated three research
trajectories, and provided the materials and interview
transcripts for the case study.\\
\vspace{-3mm}

\noindent \textbf{Zhiyu Chen} supervised the project, guided the
research direction, and revised the manuscript.

\section{System Details}
\label{app:impl}

\paragraph{Interviewer.}
In each turn, the interviewer model reads the current message, selected history, a working memory, the current graph, and passages retrieved from the uploaded materials, and then proposes a reply, its next question, and changes to the graph.
Each uploaded document is made searchable page by page.
A recall plan tracks which items are unexplored, discussed, or deferred.

\paragraph{Input and models.}
Authors type their answers or dictate them through a built-in speech-to-text service (Whisper large-v3-turbo).
They choose the interview model themselves, either with an API key for any OpenAI-compatible model or, in the local build, by signing in with a ChatGPT subscription.

\paragraph{Canvas Assistant.}
Edits with unclear targets are also previewed before they apply.
When the assistant records a small fact without a source, it offers to collect evidence for it in the interview, and a request that needs recollection returns the author to the interview with the topic already filled in.

\paragraph{Submission.}
The Review page shows the graph to be submitted and lists states that no confirmed or adopted relation connects.
Unadopted candidates and rejected items remain in the project but are excluded from the submitted version.
Submission requires email verification and consent that covers the graph and the project's interview transcripts (Appendix~\ref{app:consent}), and submitted versions are reviewed and exported by the collection team.

\section{Chatbot Comparison Protocol}
\label{app:chatbot}
Two authors each reconstructed one completed project a second time, using a general-purpose chatbot, after they had annotated it with \sys{}.
The chatbot used GPT-6.2 Astra, the same model as the \sys{} interviews.
Each author uploaded the same materials used in \sys{} and could not view the graph produced with \sys{}.
The chatbot received the following instructions at the start of the conversation.

\begin{quote}\small
You are helping me reconstruct the research trajectory of one of my projects as a Research Progress Graph. Ask me one question at a time about how the project actually developed, including ideas we considered but never implemented. Record each research state with one of eight types: Research Question, Idea Update, Insight, Challenge, Literature Search, Literature, Code \& Experiment Plan, or Experimental Result. Record each transition with its source states, its target state and the reasoning behind it. For every state and transition, cite its source: a quotation from my messages, or a quotation from the uploaded materials with its page. If I only say that one thing happened before another, record the order but do not draw a transition. At the end, output the graph as a table of states and a table of transitions.
\end{quote}

For each project and condition, eight objects were sampled at random, four of them transitions.
All sampled objects were converted to the same plain table, with interface marks and condition labels removed.
The two auditors received them in random order and applied the protocol of Section~\ref{sec:eval} without knowing which condition produced them. An object counts as having no basis when neither the materials nor the author's messages contain anything that supports it, and a transition counts as presenting order as causation when its only support states that the source came before the target.

\section{Consent Text}
\label{app:consent}

Before submitting, authors verify their email address and agree to the following statement: ``I agree to share this trajectory and all AI interview transcripts in this Project with the research team for research data collection and agent improvement. Model training or public release requires separate permission.'' Canvas Assistant conversations are not part of the submission.

\section{Interface Views}
\label{app:screens}

\begin{figure}[H]
\centering
\begin{subfigure}[t]{.49\textwidth}
\centering
\vspace{0pt}
\includegraphics[width=\linewidth]{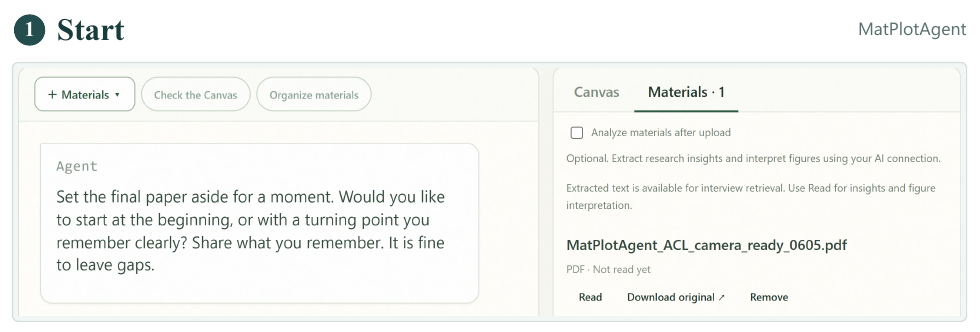}
\caption{Starting the interview.}
\label{fig:mpa-app-start}
\end{subfigure}\hfill
\begin{subfigure}[t]{.49\textwidth}
\centering
\vspace{0pt}
\includegraphics[width=\linewidth]{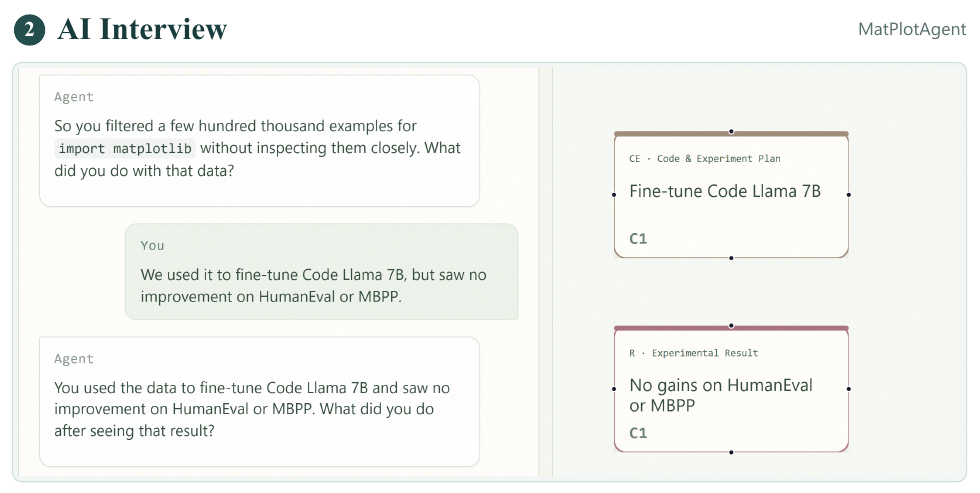}
\caption{Reconstructing the fine-tuning attempt.}
\label{fig:mpa-app-ai-interview}
\end{subfigure}

\vspace{6pt}
\begin{subfigure}[t]{.49\textwidth}
\centering
\vspace{0pt}
\includegraphics[width=\linewidth]{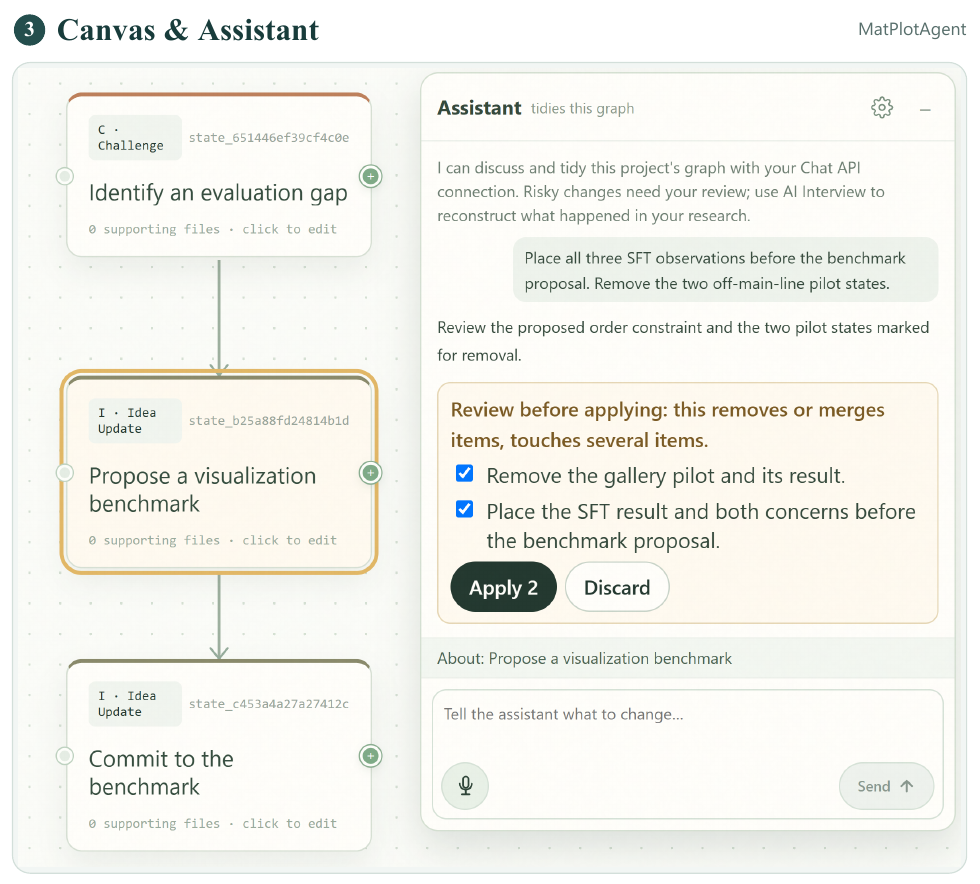}
\caption{Refining the graph with the Canvas Assistant.}
\label{fig:mpa-app-canvas-assistant}
\end{subfigure}\hfill
\begin{subfigure}[t]{.49\textwidth}
\centering
\vspace{0pt}
\includegraphics[width=\linewidth]{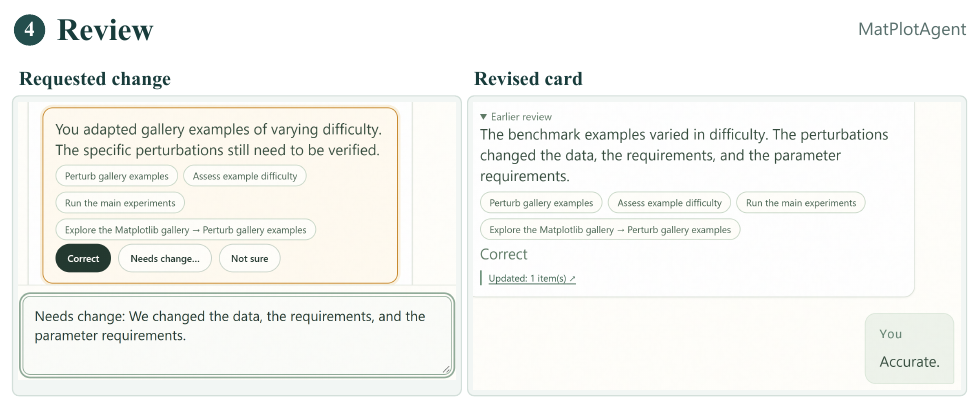}
\caption{Revising a review card.}
\label{fig:mpa-app-review}
\end{subfigure}
\caption{Interface views from the MatPlotAgent session.}
\label{fig:mpa-app}
\end{figure}

Figure~\ref{fig:mpa-app} shows full screens from the MatPlotAgent session in Section~\ref{sec:case}.
In Figure~\ref{fig:mpa-app-start}, the paper and repository have been uploaded, and the interviewer asks where the author's recollection should begin.
In Figure~\ref{fig:mpa-app-ai-interview}, the author recalls that fine-tuning Code Llama~7B brought no gain, and the draft graph records the attempt and its outcome as separate states.
In Figure~\ref{fig:mpa-app-canvas-assistant}, the Canvas Assistant previews two requested edits before applying them.
Figure~\ref{fig:mpa-app-review} shows the author answering \textit{Needs change} and the revised card that records the added details.
Screens (c) and (d) were reproduced on a copy of the project.

\twocolumn
\section{MatPlotAgent Interview Transcript}
\label{app:matplotagent-transcript}
This English translation follows all 95 turns of the original Chinese interview of an intermediate version; Sections~\ref{sec:case} and~\ref{sec:eval} cite turns by number. Draft review cards appear in the turns in which they were shown.

\begingroup
\raggedbottom
\definecolor{mpaInterviewFill}{gray}{0.967}
\definecolor{mpaInterviewBorder}{gray}{0.79}
\definecolor{mpaResearcherFill}{gray}{0.925}
\definecolor{mpaResearcherBorder}{gray}{0.70}
\definecolor{mpaTranscriptInk}{gray}{0.18}
\definecolor{mpaTranscriptMuted}{gray}{0.32}
\long\def\mpaPrintTurn#1#2#3{%
  \par\addvspace{4.5pt}%
  \begingroup
  \def\mpaWho{#2}\def\mpaResearcher{Researcher}%
  \setlength{\fboxsep}{4.8pt}\setlength{\fboxrule}{.45pt}%
  \ifx\mpaWho\mpaResearcher
    \def\mpaFill{mpaResearcherFill}\def\mpaBorder{mpaResearcherBorder}%
    \def\mpaIndent{\hspace*{6pt}}%
  \else
    \def\mpaFill{mpaInterviewFill}\def\mpaBorder{mpaInterviewBorder}%
    \let\mpaIndent\relax
  \fi
  \noindent\mpaIndent
  \fcolorbox{\mpaBorder}{\mpaFill}{%
    \begin{minipage}{\dimexpr\linewidth-2\fboxsep-2\fboxrule-6pt\relax}
      \raggedright\setlength{\parindent}{0pt}\setlength{\parskip}{0pt}%
      \fontsize{9.5}{11.7}\selectfont
      {\sffamily\fontsize{8.4}{10}\selectfont\bfseries
       \textcolor{mpaTranscriptInk}{#2}}\hfill
      {\sffamily\fontsize{7.4}{9}\selectfont
       \textcolor{mpaTranscriptMuted}{Turn~#1}}\par
      \vspace{1.8pt}\noindent #3\par
    \end{minipage}}%
  \par\endgroup}
\newcommand{\mpaDraftReview}{%
  \par\nobreak\smallskip
  {\color{mpaInterviewBorder}\hrule height .4pt}%
  \nobreak\smallskip
  \noindent{\sffamily\fontsize{8}{9.5}\selectfont\bfseries
  \textcolor{mpaTranscriptMuted}{Draft review}}\par\nobreak\noindent\ignorespaces}

\mpaPrintTurn{01}{AI Interview}{%
Set the final paper aside for a moment. Would you like to start at the beginning, or with a turning point you remember clearly? Share what you remember. It is fine to leave gaps.
}

\mpaPrintTurn{02}{Researcher}{%
At first we wanted to study code LLMs. GPT-3.5-turbo and GPT-4 could already write code, but their main selling point was the chatbot. Llama had released a dedicated model, Code Llama. So our original idea was to study code LLMs. We then chose visualization code as our area within coding because we could see the result. That felt more intuitive than getting a single dry number on HumanEval or MBPP.
}

\mpaPrintTurn{03}{AI Interview}{%
You first wanted to study code LLMs, and visualization appealed to you because you could see the result. After choosing that direction, what is the first thing you remember actually doing?
}

\mpaPrintTurn{04}{Researcher}{%
I think there were some public code datasets for SFT. StarCoder, maybe? We started by cleaning the data and filtering out the Matplotlib code from StarCoder, if that was the dataset.
}

\mpaPrintTurn{05}{AI Interview}{%
You remember cleaning the data first. We can leave open whether it was StarCoder. After filtering for Matplotlib, do you remember what most of the code looked like?
}

\mpaPrintTurn{06}{Researcher}{%
I didn't look closely. I think we filtered out a few hundred thousand examples, using \texttt{import matplotlib} as the criterion.
}

\mpaPrintTurn{07}{AI Interview}{%
So you filtered a few hundred thousand examples for \texttt{import matplotlib} without inspecting them closely. What did you do with that data?
}

\mpaPrintTurn{08}{Researcher}{%
We used it to fine-tune Code Llama 7B, but saw no improvement on HumanEval or MBPP.
}

\mpaPrintTurn{09}{AI Interview}{%
You used the data to fine-tune Code Llama 7B and saw no improvement on HumanEval or MBPP. What did you do after seeing that result?
}

\mpaPrintTurn{10}{Researcher}{%
By then we'd been on the project for a month or two, and our mentor wanted us to pivot. We looked over the filtered data and felt the quality might not be good enough. I went to the Matplotlib website to look at the documentation and gallery examples, wondering whether we could generate synthetic SFT data from those seed examples or the guidance in the documentation.
}

\mpaPrintTurn{11}{AI Interview}{%
At that point you started considering synthesizing SFT data from the official materials. What was the first thing you actually tried with that idea?
}

\mpaPrintTurn{12}{Researcher}{%
We never implemented that idea. I can't remember exactly why. I vaguely remember feeling that data synthesis wasn't mature enough at the time, and we didn't dare bet on it.
}

\mpaPrintTurn{13}{AI Interview}{%
Understood. You didn't implement synthesis, and we'll leave the reason uncertain. What is one thing you remember actually doing next?
}

\mpaPrintTurn{14}{Researcher}{%
I think we used a few Matplotlib gallery examples as pilot cases to test GPT-4. It could already do some of them. It even looked like memorization: GPT-4 could write the correct visualization code for some unchanged examples, but got them wrong after small perturbations.
}

\mpaPrintTurn{15}{AI Interview}{%
You remember GPT-4 getting some gallery examples right as given and failing after small changes. Do you recall a specific example, what you changed, and where GPT-4 went wrong?
}

\mpaPrintTurn{16}{Researcher}{%
I don't remember this part clearly. Please leave it blank and try a different lead.
}

\mpaPrintTurn{17}{AI Interview}{%
Okay, we'll leave the specific example open. Going back to your mentor suggesting a pivot, do you remember what new direction they proposed?
}

\mpaPrintTurn{18}{Researcher}{%
I was the one who first suggested to our mentor that we build a benchmark like HumanEval or MBPP. If we wanted to do visualization coding but didn't even have a benchmark, we had no way to tell how well we were doing. Our mentor hesitated at first. Later we met with another postdoc, who also recommended building a benchmark. Only then did we fully pivot.
}

\mpaPrintTurn{19}{AI Interview}{%
So you proposed the benchmark first, and the later meeting with the postdoc settled the change of direction. After deciding to build it, what is the first thing you remember doing?
}

\mpaPrintTurn{20}{Researcher}{%
My earlier experience digging through the Matplotlib documentation and gallery examples came in handy. I looked through the Matplotlib examples, picked ones at different difficulty levels, and perturbed them to make benchmark samples.
}

\mpaPrintTurn{21}{AI Interview}{%
Your earlier work with the documentation and gallery fed into building the benchmark. How did you judge the difficulty of an example?
}

\mpaPrintTurn{22}{Researcher}{%
I looked at how complex the final plot was. Every gallery example also came with code, so I looked at the complexity of that code and at how common the chart type was. Familiar charts like line, bar, and pie charts seemed easy. The more advanced Matplotlib charts seemed harder.
}

\mpaPrintTurn{23}{AI Interview}{%
So you judged difficulty from the resulting plot, the code, and how common the chart type was. Once you'd chosen an example, what kinds of perturbations did you usually make?
}

\mpaPrintTurn{24}{Researcher}{%
Could you see if it's in my paper? I don't remember all the details myself. I would think we wrote it up.
}

\mpaPrintTurn{25}{AI Interview}{%
I checked the paper excerpts available here. Page 3 says you selected one or two examples from each Matplotlib Gallery category, covering different difficulty levels, and looked to the OriginLab GraphGallery for more advanced examples. The excerpts don't spell out the perturbations, so I can't tell yet whether the full paper describes them. I'll leave that part open.
\par\smallskip
Once you had the benchmark samples, what do you remember happening the first time you tested a model on them?
}

\mpaPrintTurn{26}{Researcher}{%
Nothing in particular. My impression is that once we'd made the benchmark samples, we went straight into running the main experiments.
}

\mpaPrintTurn{27}{AI Interview}{%
You remember going straight into the main experiments after making the benchmark samples. How did you score the plots the models generated?
}

\mpaPrintTurn{28}{Researcher}{%
It's in the paper.
}

\mpaPrintTurn{29}{AI Interview}{%
The paper says GPT-4V compared the reference plot with the model-generated plot and gave a score from 0 to 100. You then checked the correlation with human scores.
\par\smallskip
I can get the final scoring procedure from the paper. Do you remember where the idea of using GPT-4V as the evaluator came from?
}

\mpaPrintTurn{30}{Researcher}{%
We clearly couldn't expect people to evaluate 100 examples by hand. If we wanted the benchmark to see wider use, the evaluation had to be automatic. Since we were evaluating visualizations, we thought we could have a VLM compare the generated plot with the reference plot for similarity.
}

\mpaPrintTurn{31}{AI Interview}{%
You wanted wider adoption and saw the burden of evaluating 100 samples by hand, so you opted for automatic evaluation and thought of using a VLM to compare plots. When you first tried it, how did you check whether its scores made sense?
}

\mpaPrintTurn{32}{Researcher}{%
I manually compared the scores with the generated and reference plots. My gut feeling was that the scores were similar to human judgments. After that, we collected human ratings and calculated agreement with the VLM scores. I think that's in the paper?
}

\mpaPrintTurn{33}{AI Interview}{%
Yes. The paper describes a human evaluation and reports a strong correlation between human and automatic scores. You've filled in the preliminary check: you first compared plots and scores by hand, got the impression they agreed with human judgment, and then collected formal ratings.
\par\smallskip
Do you remember a particular score that caught your attention during that initial check?
}

\mpaPrintTurn{34}{Researcher}{%
I don't remember this part clearly. Please leave it blank and try a different lead.
}

\mpaPrintTurn{35}{AI Interview}{%
Okay, we'll leave the specific scoring example open. Turning to the MatPlotAgent method, do you remember where the original idea of using an agent to make plots came from?
}

\mpaPrintTurn{36}{Researcher}{%
Agents were just starting to become popular. Another group at Tsinghua had built XAgent, but that was a general-purpose agent. We thought we could build a visualization agent to improve GPT-4's success rate. Then, looking at the weaknesses of direct generation, we realized a VLM could give feedback about what the code had drawn poorly, and the code LLM could iteratively fix it.
}

\mpaPrintTurn{37}{AI Interview}{%
You first wanted a visualization agent to improve GPT-4's success rate, then considered having a VLM give feedback so a code LLM could make iterative repairs. What specifically went wrong in direct generation that made you think of visual feedback?
}

\mpaPrintTurn{38}{Researcher}{%
Overlapping elements in the plot, things in the wrong place, poor visual appearance. Purely visual errors like those.
}

\mpaPrintTurn{39}{AI Interview}{%
Understood: overlap, misplaced elements, and poor visual appearance. After bringing in VLM feedback, do you remember one of the first times you actually tried to fix a plot?
}

\mpaPrintTurn{40}{Researcher}{%
It definitely had an effect, anyway. Then we tested the approach more broadly.
}

\mpaPrintTurn{41}{AI Interview}{%
You remember that visual feedback helped, and you then tested the method more broadly. What result first stood out to you in that broader testing?
}

\mpaPrintTurn{42}{Researcher}{%
I guess the results were in line with what we expected. GPT-4 and GPT-3.5-turbo didn't score particularly high. The task really was difficult. After that, we started writing the paper.
}

\mpaPrintTurn{43}{AI Interview}{%
You remember that the scores were in line with expectations, that GPT-4 and GPT-3.5-turbo didn't score very high, and that you then started writing. When you began, what did you want to present as the main contribution?
}

\mpaPrintTurn{44}{Researcher}{%
It's in the paper.
}

\mpaPrintTurn{45}{AI Interview}{%
The paper lists MatPlotBench, the automatic scoring method, and the MatPlotAgent framework as the main contributions. I can fill those in from the paper.
\par\smallskip
Between starting the draft and submitting it, is there a discussion or revision that you remember particularly clearly?
}

\mpaPrintTurn{46}{Researcher}{%
There were probably two main turning points. The first was seeing no gains after fine-tuning Code Llama, dropping SFT and turning to an agent. The second was filling the gap left by the lack of a benchmark. Alongside the method, we would also build a benchmark.
}

\mpaPrintTurn{47}{AI Interview}{%
You recall two major turns: moving from SFT to an agent after the scores did not improve, and adding a benchmark to fill the evaluation gap. Going back to the first one, how did you and your mentor discuss dropping SFT?
}

\mpaPrintTurn{48}{Researcher}{%
Our mentor felt that SFT was a bottomless pit, with no telling when we'd see results, so we pivoted.
}

\mpaPrintTurn{49}{AI Interview}{%
So your mentor was concerned that continued investment in SFT had no clear payoff date. What did you personally think about dropping it?
}

\mpaPrintTurn{50}{Researcher}{%
I suppose I agreed, because filtering existing data was getting hard to sustain, I wasn't confident about synthesizing data from scratch, and building a benchmark and an agent seemed a surer bet.
}

\mpaPrintTurn{51}{AI Interview}{%
You leaned toward the pivot too: filtering existing data was getting difficult and you lacked confidence in synthesis. When you say the benchmark and the agent seemed more certain, what specifically did you feel confident you could build?
}

\mpaPrintTurn{52}{Researcher}{%
Haven't I annotated enough yet?
}

\mpaPrintTurn{53}{AI Interview}{%
Yes, you have. We've recorded the two major turns and the exploration of the data, benchmark, evaluation, and agent. I was probing too far into the details. Sorry. We can leave what you don't remember open. There's no need to keep digging through side topics just for the annotation.
\par\smallskip
Shall we stop here for this round?
}

\mpaPrintTurn{54}{Researcher}{%
How do I save and exit?
}

\mpaPrintTurn{55}{AI Interview}{%
We can end the interview here. You don't need to answer any more research questions. Your account is in the current context, but I can't verify how this interface saves it.
\par\smallskip
Which Save, Back, or Exit controls can you see on the page?
}

\mpaPrintTurn{56}{Researcher}{%
Please first assess whether we've recovered the main sequence well enough, then walk me through reviewing the existing RPG draft in chat. If the main sequence is sufficient, start with a key transition. If an important causal link is still missing, ask just one necessary question. Minor details can remain unknown. Please don't keep pursuing side topics indefinitely.
}

\mpaPrintTurn{57}{AI Interview}{%
We have most of the main sequence: the initial interest in code LLMs, the SFT attempt, the turn to an agent, the addition of a benchmark, automatic evaluation, visual feedback, and experiments. Your account supports the main reasons for changing direction. We can begin reviewing in chat and leave minor details open. Let's start with the decision to drop SFT.
\mpaDraftReview
You recall that fine-tuning Code Llama 7B brought no gains on HumanEval or MBPP. Your mentor felt SFT was a bottomless pit with no clear prospect of results and decided to pivot. You recall your reaction as ``I suppose I agreed.'' Filtering existing data was hard to sustain, you lacked confidence in synthesizing data from scratch, and the benchmark and agent seemed more certain. Those judgments supported dropping SFT and moving to an agent. This account makes no general claim that SFT is ineffective and preserves your qualified agreement.
\par\smallskip
Is this account of the main events and your reasons accurate? You can correct it or say you don't remember. This is a draft review. The final version will be confirmed during standardization.
}

\mpaPrintTurn{58}{Researcher}{%
Accurate.
}

\mpaPrintTurn{59}{AI Interview}{%
I've recorded your acceptance of that part of the draft. Let's review the other major turn: why you included a benchmark in the project.
\mpaDraftReview
You recall that without a visualization coding benchmark you could not tell how well a method worked. You proposed building a benchmark like HumanEval or MBPP to your mentor. Your mentor initially hesitated. Later another postdoc also recommended a benchmark in a meeting, and only then did you fully commit. You described the turn as filling an evaluation gap by building a benchmark alongside the method.
\par\smallskip
Is this account of the main events and your reasons accurate? You can correct it or say you don't remember. This is a draft review. The final version will be confirmed during standardization.
}

\mpaPrintTurn{60}{Researcher}{%
Accurate.
}

\mpaPrintTurn{61}{AI Interview}{%
I've recorded your acceptance of the benchmark transition. Let's review how visual feedback became part of the method, a key decision in the agent design.
\mpaDraftReview
You recall that direct generation produced purely visual errors such as overlap, misplaced elements, and poor appearance. That prompted the idea of having a VLM identify problems in the plot and provide feedback for a code LLM to repair them iteratively. You remember that visual feedback ``definitely had an effect'' and that you then tested the method more broadly. No specific improvement or quantitative gain has been recovered so far.
\par\smallskip
Is this account of the main events and your reasons accurate? You can correct it or say you don't remember. This is a draft review. The final version will be confirmed during standardization.
}

\mpaPrintTurn{62}{Researcher}{%
Accurate.
}

\mpaPrintTurn{63}{AI Interview}{%
I've recorded your acceptance of the visual feedback summary. Let's finish by reviewing automatic evaluation. After that we can hand off the draft and leave minor details open.
\mpaDraftReview
You recall that 100 examples were difficult to evaluate by hand and that wider use of the benchmark required automatic evaluation. Since the output was visual, you thought a VLM could compare the generated and reference plots. You first compared scores and plots by hand and got the impression that they were similar to human judgments. You then collected human ratings and calculated agreement with the VLM scores. The first check was an informal impression. Your account did not recover a numerical agreement value.
\par\smallskip
Is this account of the main events and your reasons accurate? You can correct it or say you don't remember. This is a draft review. The final version will be confirmed during standardization.
}

\mpaPrintTurn{64}{Researcher}{%
After getting the initial impression that they were similar, we did a human evaluation and compared it with the automatic evaluation to measure agreement. We included that in the final paper.
}

\mpaPrintTurn{65}{AI Interview}{%
Understood. You first thought they seemed similar, then ran a formal human evaluation, measured agreement with the automatic evaluation, and included it in the paper. That's consistent with the draft. Is the other part of the summary accurate too: adopting automatic evaluation to make the benchmark easier to use and having a VLM compare generated plots with reference plots?
}

\mpaPrintTurn{66}{Researcher}{%
Accurate.
}

\mpaPrintTurn{67}{AI Interview}{%
I've recorded your acceptance of the automatic evaluation summary. We've finished reviewing the main passages in chat.
\par\smallskip
The recovered sequence is a shift to an agent after Code Llama SFT produced no gains, the addition of a benchmark, VLM feedback for visual errors, and automatic evaluation checked against human ratings. You accepted these four key summaries. The dataset name, specific perturbation cases, and quantitative gains remain unknown. Other items have not been checked individually.
\par\smallskip
The session has been saved automatically. Click ``Save and return'' to exit. Later, export the full draft JSON and chat for Ruochen's standardized RPG annotator. You'll confirm the final version there. This chat review concerns the draft.
}

\mpaPrintTurn{68}{Researcher}{%
There are still lots of states we haven't checked.
}

\mpaPrintTurn{69}{AI Interview}{%
That's right. We checked four key summaries, and quite a few states remain uncovered. We can review related experiences in groups without clicking every node. Let's start with choosing the initial direction and preparing the SFT data.
\mpaDraftReview
You recall first wanting to study code LLMs. GPT-3.5-turbo and GPT-4 could already write code, but the chatbot was their main selling point, while Llama offered a dedicated model, Code Llama. You chose visualization code because you could see the result more directly than a numerical score on HumanEval or MBPP. You then filtered public code for \texttt{import matplotlib}. You recall ``a few hundred thousand examples,'' without closely inspecting them at first. Whether the dataset was StarCoder remains uncertain. The filtered data was used to fine-tune Code Llama 7B.
\par\smallskip
Is this account of the main events and your reasons accurate? You can correct it or say you don't remember. This is a draft review. The final version will be confirmed during standardization.
}

\mpaPrintTurn{70}{Researcher}{%
Accurate.
}

\mpaPrintTurn{71}{AI Interview}{%
I've recorded your acceptance of the starting point and SFT data preparation summary. Let's check the experience of consulting the official materials and considering synthetic data without implementing it, preserving the parts you don't remember clearly.
\mpaDraftReview
You recall that a month or two into the project, your mentor wanted the team to pivot. On reviewing the filtered data, you felt its quality might not be good enough. You consulted the Matplotlib documentation and gallery examples to consider synthesizing SFT data from seed examples or documentation guidance. Synthesis was never implemented. You cannot remember exactly why. You vaguely recall thinking that synthesis ``wasn't mature enough at the time, and we didn't dare bet on it.'' Both the tentative judgment about quality and the uncertainty about the motivation remain part of this account.
\par\smallskip
Is this account of the main events and your reasons accurate? You can correct it or say you don't remember. This is a draft review. The final version will be confirmed during standardization.
}

\mpaPrintTurn{72}{Researcher}{%
Accurate.
}

\mpaPrintTurn{73}{AI Interview}{%
I've recorded your acceptance of that summary. Let's check the gallery pilot. The specific cases can remain open.
\mpaDraftReview
You tentatively recall using a few Matplotlib gallery examples to test GPT-4. It could produce correct visualization code for some unchanged examples, but small perturbations caused failures. At the time you described this as possible memorization. The pilot remains a tentative recollection, and memorization is your interpretation. The specific examples, perturbations, and failures have not been recovered.
\par\smallskip
Is this account of the main events and your reasons accurate? You can correct it or say you don't remember. This is a draft review. The final version will be confirmed during standardization.
}

\mpaPrintTurn{74}{Researcher}{%
That's accurate, but it seems peripheral to the main line of the project. Could we remove it?
}

\mpaPrintTurn{75}{AI Interview}{%
Yes. We can leave the pilot out of the main draft. You haven't recalled a key causal connection involving it. You accepted the description as accurate. I'll record your request to omit it during standardization. The nodes haven't been deleted and the original chat is retained. Next let's check benchmark construction, which directly concerns the main project.
\mpaDraftReview
You recall that consulting the Matplotlib documentation and gallery earlier helped when you built the benchmark. You selected examples of different difficulty levels and perturbed them into benchmark samples. You judged difficulty mainly from the complexity of the plot, the example code, and the familiarity of the chart type. Line, bar, and pie charts seemed easy, while more advanced charts seemed harder. Your impression was that the main experiments followed benchmark construction. The specific perturbations still need to be verified.
\par\smallskip
Is this account of the main events and your reasons accurate? You can correct it or say you don't remember. This is a draft review. The final version will be confirmed during standardization.
}

\mpaPrintTurn{76}{Researcher}{%
Please remove it from the draft too.
}

\mpaPrintTurn{77}{AI Interview}{%
The main draft summary now omits the pilot. You also asked to delete the two pilot nodes and the associated exploration cards. The current interface has no delete operation, so the graph items remain. I'll pass along the removal request with the full draft for standardization and keep the original chat. I haven't counted the benchmark construction summary as accepted.
}

\mpaPrintTurn{78}{Researcher}{%
OK, let's continue the review.
}

\mpaPrintTurn{79}{AI Interview}{%
Let's return to the unanswered benchmark construction summary. You drew on your experience with the official documentation and gallery, selected examples at different difficulty levels, and perturbed them. You judged difficulty by plot complexity, code complexity, and how common the chart type was. Your impression was that the main experiments followed construction of the samples. You still don't remember the specific perturbations. Is that accurate?
}

\mpaPrintTurn{80}{Researcher}{%
The perturbations included changes to the data, the requirements, and the parameter requirements. Wasn't that in the paper?
}

\mpaPrintTurn{81}{AI Interview}{%
You've supplied the specific perturbations, and I'll add them to the draft. The excerpt available here doesn't cover that part, so I can't tell whether the full paper does. I should have said that the details had not yet been recovered. Let's check the revised summary.
\mpaDraftReview
You recall that your earlier work with the Matplotlib documentation and gallery helped you build the benchmark. You chose examples of varying difficulty and perturbed them into benchmark samples. The changes concerned the data, the requirements, and the parameter requirements. Difficulty depended on plot complexity, code complexity, and familiarity of the chart type. Line, bar, and pie charts seemed relatively easy, and more advanced figures seemed harder. You recall that the main experiments followed the construction of the benchmark samples.
\par\smallskip
Is this account of the main events and your reasons accurate? You can correct it or say you don't remember. This is a draft review. The final version will be confirmed during standardization.
}

\mpaPrintTurn{82}{Researcher}{%
Accurate.
}

\mpaPrintTurn{83}{AI Interview}{%
I've recorded your acceptance of the benchmark construction summary. Let's review where the agent idea came from, which we haven't covered fully yet.
\mpaDraftReview
You recall that agents were just starting to attract attention and another group at Tsinghua had built a general-purpose agent called XAgent. In that context, you thought of making a visualization agent to improve GPT-4's success rate. This records the inspiration you recall without attributing any use of XAgent's code or architecture to your team.
\par\smallskip
Is this account of the main events and your reasons accurate? You can correct it or say you don't remember. This is a draft review. The final version will be confirmed during standardization.
}

\mpaPrintTurn{84}{Researcher}{%
Accurate. We didn't use XAgent's code or architecture.
}

\mpaPrintTurn{85}{AI Interview}{%
I've recorded your acceptance and the clarification that you didn't use XAgent's code or architecture. Let's finish by checking the main experimental results while keeping the different test settings unspecified.
\mpaDraftReview
Your recollection of the main results is that they were probably in line with expectations. GPT-4 and GPT-3.5-turbo didn't score very high, and you felt the task really was hard. The qualification in ``I guess the results were in line with what we expected'' is retained. Your account doesn't distinguish which specific test settings those scores came from or give exact values.
\par\smallskip
Is this account of the main events and your reasons accurate? You can correct it or say you don't remember. This is a draft review. The final version will be confirmed during standardization.
}

\mpaPrintTurn{86}{Researcher}{%
The specific settings and scores are all in the paper.
}

\mpaPrintTurn{87}{AI Interview}{%
Understood. We can get the settings and scores from the paper without asking you to reproduce them from memory. The excerpts here are insufficient for a complete extraction. I'm only checking your judgment at the time: you felt that the results were probably in line with expectations and the models' low scores showed that the task was hard. Is that part accurate?
}

\mpaPrintTurn{88}{Researcher}{%
Accurate.
}

\mpaPrintTurn{89}{AI Interview}{%
I've recorded your acceptance of that last judgment. The main draft has been assembled and checked passage by passage, from code LLMs and SFT to the visualization agent and benchmark, then visual feedback and automatic evaluation.
\par\smallskip
Uncertain recollections, experimental facts to fill in from the paper, and your request to remove the pilot nodes and related cards will go forward for standardization. Those items are still in the current graph.
\par\smallskip
The session has been saved automatically. You can click ``Save and return.'' For handoff, export the full draft JSON and chat for Ruochen's standardized RPG annotator and confirm the final version there. Reviewing the draft in chat is distinct from confirming that final graph.
}

\mpaPrintTurn{90}{Researcher}{%
How can I change the order on the timeline?
}

\mpaPrintTurn{91}{AI Interview}{%
Tell me in chat which events should change order, for example ``A should come before B.'' Also mention any that happened in parallel. You don't need to edit the nodes one by one.
\par\smallskip
I'll record your ordering correction for handoff with the draft. The interface instructions available here don't include a timeline-reordering operation, so I can't guarantee the displayed order will change immediately. The order in which you recalled the events will not automatically be treated as their historical order.
\par\smallskip
Which events would you like to put in a different order?
}

\mpaPrintTurn{92}{Researcher}{%
The SFT scores didn't improve, our mentor thought SFT was a bottomless pit, and I thought it was getting hard to keep filtering existing data and had little confidence in synthesizing data from scratch.
\par\smallskip
All three should come before I proposed the benchmark to my mentor.
}

\mpaPrintTurn{93}{AI Interview}{%
I've recorded that three things happened before you proposed the benchmark to your mentor: the lack of SFT gains, your mentor's concern that SFT was a bottomless pit, and your sense that filtering was hard to sustain and synthesizing data from scratch was uncertain. I won't infer the order among those three.
\par\smallskip
The correction will be handed off with the draft and chat. The order displayed on the page has not changed.
}

\mpaPrintTurn{94}{Researcher}{%
The order displayed on the page has not changed.
\par\smallskip
Why?
}

\mpaPrintTurn{95}{AI Interview}{%
In my last turn I only recorded your correction in the handoff notes. I didn't change the displayed order. The operations I can submit don't include a separate timeline-order field, and I can't substitute a causal edge for a ``happened before'' relation. My earlier advice to ``just tell me in chat'' was imprecise: I can record your correction but cannot directly reorder the page.
\par\smallskip
Your correction is recorded: all three came before you proposed the benchmark, with no order specified among them. The session will save automatically. When the full draft JSON and chat are exported, Ruochen's standardized RPG annotator can use the correction, and you can confirm the final version.
}
\clearpage
\endgroup
\end{document}